\documentclass{article}

\usepackage{microtype}
\usepackage{graphicx}
\usepackage{booktabs}
\usepackage{amsmath}
\usepackage{amssymb}
\usepackage{longtable}
\usepackage{hyperref}
\usepackage[preprint]{icml2027}

\icmltitlerunning{Giving LLM Agents a Body: Zero-Shot Whole-Body Operation of Humanoid Robots}

\begin{document}

\twocolumn[
\icmltitle{Giving LLM Agents a Body: \\ Zero-Shot Whole-Body Operation of Humanoid Robots}

\begin{icmlauthorlist}
\icmlauthor{Yan Gong}{bu}
\icmlauthor{Zheng Chu}{unnc}
\icmlauthor{Hari Mohan Pandey}{bu}
\icmlauthor{Jingrui Hou}{whu}
\end{icmlauthorlist}

\icmlaffiliation{bu}{School of Computing and Engineering, Bournemouth University, Poole, U.K.}
\icmlaffiliation{unnc}{Department of Electrical and Electronic Engineering, University of Nottingham Ningbo China, Ningbo, China}
\icmlaffiliation{whu}{School of Information Management, Wuhan University, Wuhan, China}

\icmlcorrespondingauthor{Yan Gong}{ygong@bournemouth.ac.uk}

\icmlkeywords{Humanoid robots, large language models, agents, loco-manipulation, generalization}

\vskip 0.3in
]

\printAffiliationsAndNotice{}

\begin{abstract}
LLM agents such as Codex and OpenCode live in the world of software. We extend them into the physical world by giving them a body. An off-the-shelf command-line (CLI) agent can then operate a full humanoid robot: it walks, squats, and uses both hands to finish household tasks, with no robot training and no task-specific code. What makes this possible is Agent2Body, an operating platform between the agent and a whole-body controller. It offers short commands that move the whole body, images and distances on demand, and a receipt after every motion that says how far the robot moved, what is still missing, and what the fingers feel. On all 234 tasks of the LocoManiLab benchmark, GPT-6.3 Astra, running in the Codex CLI agent, solves 163 tasks, against 129 for XR-1, the best vision-language-action (VLA) model. When the tasks change from seen to unseen, the success rate of XR-1 falls from 86.0\% to 33.3\%, while the agent stays level, at 70.0\% and 68.3\%. The agent also solves 49 of the 76 unseen tasks that none of the four VLAs can do, and 113 of its 163 successes include at least one correction that it made by itself. Agent2Body works with three language models and two agent programs, including an open-weight model that runs entirely on local hardware. Agents made for software can thus work in the physical world, and the robot improves as they do.
\end{abstract}
\vspace*{0pt plus 1fill}

\section{Introduction}

\begin{figure*}[t]
\centering
\includegraphics[width=\textwidth]{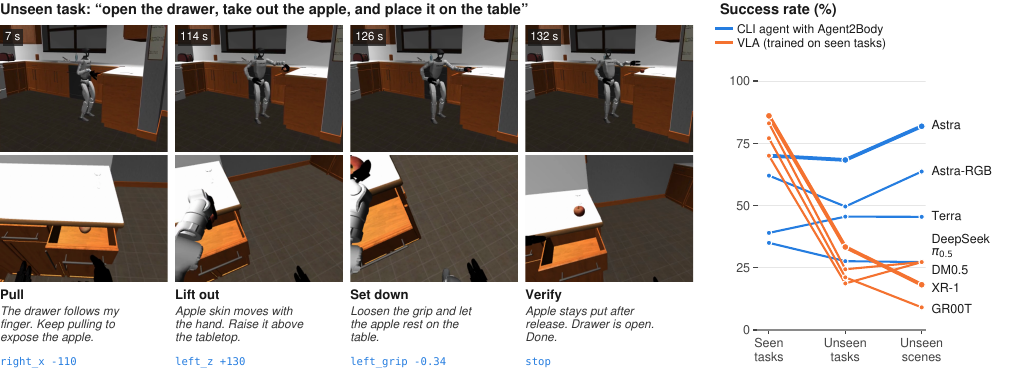}
\caption{\textbf{An off-the-shelf LLM agent operates a humanoid on tasks that nobody trained it for.} \textbf{Left:} an unseen three-stage task carried out by Astra (GPT-6.3 Astra in Codex). The top row is an outside view for the reader. The bottom row is the head camera, the only camera the agent has. Text in italics shortens the notes that the agent wrote with each command, and blue text is the command. Times are robot time. \textbf{Right:} success rate on the seen tasks, unseen tasks, and unseen scenes of LocoManiLab. The VLAs drop steeply once the task is new. The agents hold their level.}
\label{fig:teaser}
\end{figure*}

Humanoid robots are learning tasks quickly. Vision-language-action (VLA) models trained on teleoperated demonstrations now walk to a desk, close a drawer, or put a cup into a basket with high reliability \citep{rt2,openvla,pi05,gr00tn1}. They have not learned to change tasks. On LocoManiLab, a public benchmark of 234 humanoid tasks, the strongest published policy succeeds on 80.2\% of the tasks it was trained on and on 25.2\% of new tasks in the same rooms \citep{locomanilab}. Every new task asks for new demonstrations.

Large language models (LLMs) have the opposite profile. They know that an apple in a drawer can be taken out only after the drawer is open. They can read an image, plan several steps, notice that something went wrong, and try another way. They do this every day as agents on a computer, which run a command, read the output, and decide what to do next \citep{react,sweagent}. What they lack is a body. A humanoid has dozens of joints, must keep its balance at every moment, and does not report in words what its hands are doing.

This paper gives the agent a body. We do not build an agent for the robot. We take the LLM agents that people already use on their computers, such as Codex and OpenCode, and build a body for them. A dedicated robot agent typically has its own skills, planner, and prompts, which have to be designed, tuned, and maintained for the robot. An off-the-shelf LLM agent brings three advantages. \emph{Its way of working fits the physical world}: act, read the result, find out what went wrong, and try again. \emph{A new task is only a new sentence}, because the agent already understands what the words ask for. \emph{The robot improves when the agent improves}: progress made for software work reaches the robot without new robot data and without a change to the body. Our experiments show each of these.

The body is Agent2Body, an operating platform that sits between a command-line (CLI) agent and SONIC, a whole-body controller for the Unitree G1 humanoid \citep{sonic}. SONIC keeps the robot balanced and tracks motion. Agent2Body turns this controller into something a language model can operate, in the same way that a good console lets a person operate a machine. The agent sends one short command at a time, such as ``move the right index finger to this point'' or ``turn 20 degrees''. The platform carries it out with the whole body and returns images together with a receipt: how far each hand moved, how much distance is missing, which joints reached their limits, and whether the fingers meet resistance. Every decision about the task belongs to the agent. The platform contains no task programs, and nothing in it changes from one task to the next.

We connect three off-the-shelf CLI agents to Agent2Body and use them as they are: GPT-6.3 Astra in Codex, GPT-6.1 Terra in Codex, and the open-weight DeepSeek-V4.1-Flash in OpenCode. We refer to them as Astra, Terra, and DeepSeek. To them, the robot is one more command-line tool. With DeepSeek the whole loop, from camera image to command, runs on local machines and needs no outside service.

Figure~\ref{fig:teaser} shows what this makes possible. Asked to take an apple out of a drawer and place it on the table, the agent hooks a finger behind the handle, pulls, steps back to open the drawer further, and lifts the apple over the drawer front onto the table. No VLA in our evaluation completes this task.

We evaluate on all 234 LocoManiLab tasks, from the same initial states for every method, against VLAs trained on the demonstrations of this benchmark. Our contributions are:

\begin{itemize}
\item \textbf{A framework that extends LLM agents from software to a humanoid robot.} Agent2Body, our operating platform on top of SONIC, gives an unmodified CLI agent the ability to act with the whole body, to see, and to feel the result of each motion.
\item \textbf{The highest overall success, without robot training.} Astra solves 163 of 234 tasks, against 129 for the best VLA. From seen to unseen tasks its success rate moves from 70.0\% to 68.3\%, while that of the best VLA falls from 86.0\% to 33.3\%.
\item \textbf{An analysis of where the ability comes from.} The lead is largest on compositional tasks. The agent corrects its own mistakes, solves most of the tasks that no VLA can do, and improves with stronger models and better distance sensing.
\end{itemize}

\begin{figure*}[t]
\centering
\includegraphics[width=\textwidth]{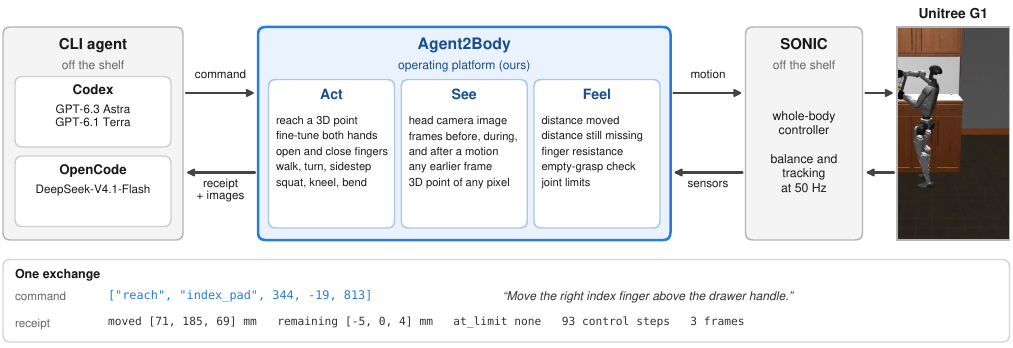}
\caption{\textbf{The framework.} Agent2Body, our operating platform, connects an off-the-shelf CLI agent to SONIC, an off-the-shelf whole-body controller. The agent sends one command at a time. Agent2Body turns it into continuous motion through SONIC and answers with images and a receipt. The bottom row shows a real exchange from the task in Figure~\ref{fig:teaser}. Distances are in millimeters, in the order forward, left, up, measured from the midpoint between the ankles.}
\label{fig:framework}
\end{figure*}

\section{Related Work}

\textbf{Humanoid policies and benchmarks.} VLA models map images and instructions to robot actions and are trained on large sets of demonstrations \citep{rt2,openvla,pi05}. GR00T \citep{gr00tn1,gr00t17}, XR-1 \citep{xr1}, and DM0.5 \citep{dm05} bring this approach to humanoids and to very large robot datasets. LocoManiLab \citep{locomanilab} trains and compares twelve such policies on the Unitree G1 with a shared controller, and separates seen tasks, unseen tasks, and unseen scenes. We use its tasks, scenes, success checks, and released policies. Our agents use none of its demonstrations.

\textbf{Whole-body control.} Learned controllers let a humanoid follow human motion or teleoperation while it keeps its balance \citep{omnih2o,humanplus,homie,amo,twist}. SONIC \citep{sonic} scales motion tracking to a single general controller. These controllers expect a person or a trained policy to send commands many times per second. Agent2Body makes such a controller usable for an operator that thinks in steps.

\textbf{Language models for robots.} SayCan \citep{saycan} and Inner Monologue \citep{innermonologue} use a language model to choose among learned skills. Code as Policies \citep{codeaspolicies}, ProgPrompt \citep{progprompt}, and CaP-X \citep{capx} let the model write programs that call perception and control functions. VoxPoser \citep{voxposer} and ReKep \citep{rekep} turn language into value maps or constraints for a motion planner. These systems are designed around the robot, and in them the model works above the motion. Our agent operates the motion itself: it chooses which finger goes where, how far to step, when to bend, and how tightly to grip, and it reads the physical result before it chooses again.

\textbf{Agents and their interfaces.} ReAct \citep{react} interleaves reasoning with actions, and SWE-agent \citep{sweagent} shows that an interface designed for a language model strongly affects how well it uses a computer. We carry this idea from the computer to the body of a robot. The agent stays the one that people use for software, and only its interface to the world is new.

\section{Agent2Body: An Operating Platform for LLM Agents}

\subsection{Design Principle}

A person who operates a machine needs controls that do what they say, a view of the work, and a sense of how the machine responds. A language model needs the same. Our principle is to \emph{expose every ability of the robot and leave every decision to the agent}. The platform never recognizes a task, never plans a route, never chooses a grasp, never retries by itself, and never tells the agent whether it has succeeded. It reports what the body can do and what the body just did.

Formally, let $\ell$ be the instruction, $g$ the operating guide, and $h_k$ the history of the episode up to decision $k$. A frozen language model $\mathcal{M}$ acts as the policy, and Agent2Body, written as $\mathcal{P}$, carries out its command on the robot:
\begin{equation}
a_k = \mathcal{M}(\ell, g, h_k), \qquad (o_{k+1}, r_{k+1}) = \mathcal{P}(a_k),
\end{equation}
where $a_k$ is a command, $o_{k+1}$ are the new images, and $r_{k+1}$ is the receipt. The history then grows to $h_{k+1} = (h_k, a_k, o_{k+1}, r_{k+1})$. A VLA is trained so that its weights fit the task. Here nothing is trained, and everything the agent learns about the current situation enters through $h_k$.

This keeps the platform general. A new task needs no change, because the platform holds no knowledge of tasks. A new language model needs no change either, because all models use the same commands. Figure~\ref{fig:framework} shows the framework.

\subsection{Act: Short Commands for the Whole Body}

A command is a short array with a name and values in physical units. Table~\ref{tab:commands} lists the main ones. They fall into three groups.

\textbf{Reaching.} The agent names a part of the hand, such as the index fingertip or the center of the grasp, and a target point $\mathbf{x}^{*}$ in millimeters. At every control step $t$ the platform computes the position $\mathbf{x}_t$ of this part from the measured joint angles and the inertial unit, and moves the hand target $\mathbf{s}_t$ that it sends to SONIC:
\begin{equation}
\mathbf{e}_t = \mathbf{x}^{*} - \mathbf{x}_t, \quad \mathbf{s}_{t+1} = \mathbf{s}_t + \mathrm{clip}(\kappa R_t \mathbf{e}_t, -\bar{s}, \bar{s}),
\end{equation}
where $\kappa$ is a gain, $R_t$ rotates the error into the axes of the pelvis, and $\bar{s}$ limits the change per step. The target $\mathbf{x}^{*}$ stays fixed in space, even if the body shifts. The motion ends when the hand has arrived, when $\lVert \mathbf{e}_t \rVert$ no longer decreases, or when its time is used up. The remaining error is part of the receipt. The agent decides whether the body may help the arm.

\textbf{Fine adjustment.} One command can change position, rotation, and grip of both hands together. This is how the agent slides a finger behind a handle, tightens a grasp in small steps, or supports a basket with one hand while the other lifts it.

\textbf{Body.} The agent can walk, turn, sidestep, squat, kneel, bend forward, lean, and raise or lower its head.

\begin{table}[t]
\caption{Main commands of Agent2Body.}
\label{tab:commands}
\centering
\footnotesize
\begin{tabular}{@{}ll@{}}
\toprule
Command & Effect \\
\midrule
\texttt{reach} part, x, y, z & move a hand part to a 3D point \\
\texttt{right\_x} 10 & move the right hand 10 mm forward \\
\texttt{both} \{...\} & adjust both hands together \\
\texttt{right\_grip} 0.4 & close the right hand by 40\% \\
\texttt{wrist} right:down & turn the palm downward \\
\texttt{walk} 300, \texttt{strafe} 200 & walk or sidestep, in mm \\
\texttt{turn} 20 & turn left by 20 degrees \\
\texttt{height}, \texttt{posture} & lower the body, squat, kneel \\
\texttt{bend}, \texttt{lean}, \texttt{head\_up} & move the upper body and head \\
\texttt{measure} [u, v], ... & 3D positions of image points \\
\texttt{frames} i & look back at an earlier motion \\
\texttt{wait} 20, \texttt{stop} & let time pass, end the episode \\
\bottomrule
\end{tabular}
\end{table}

SONIC accepts the signals of a human teleoperator: the poses of the head and both wrists, two walking sticks, and the closure of the fingers. The platform produces this stream at 50~Hz for the full duration of each command. The agent therefore works at the level of intent, and SONIC takes care of balance, stepping, and joint coordination. One command typically lasts between half a second and a few seconds of robot time.

\subsection{See: Images and Distances on Demand}
\label{sec:see}

After each command the agent receives head-camera images from the start, the middle, and the end of the motion. The change between images shows whether an object followed the hand, tipped over, or stayed where it was. The agent can also open any earlier frame of the episode, for example to find the moment when an object slipped.

An image alone does not say how far away a handle is. The agent can judge space in two ways, and we evaluate both.

\textbf{With depth (RGB-D).} Depth cameras are common on robots, and the G1 carries one in its head. With \texttt{measure}, the agent selects image points. For an image point $(u,v)$ with depth $d$ along the optical axis, the platform returns the 3D position
\begin{equation}
\mathbf{x} = d \, R_{\mathrm{cam}} K^{-1} (u, v, 1)^{\top} + \mathbf{x}_{\mathrm{cam}} ,
\end{equation}
where $K$ holds the camera intrinsics, and $R_{\mathrm{cam}}$ and $\mathbf{x}_{\mathrm{cam}}$ are the orientation and position of the camera in the body-centered frame. It also returns the offset from each hand to $\mathbf{x}$, and the receipt adds the clearance below each hand. The agent uses this the way a person uses a glance: to find the edge of a table, the thickness of a drawer front, or the gap that a finger must enter.

\textbf{Without depth (RGB).} Here the agent receives no distances and uses its own hand as a ruler. The joint angles give the 3D position of each fingertip, and the image shows the same fingertip next to the target. The agent estimates where the target is, moves the hand close to it, compares the two in the new image, and corrects. In one task it notes that it moves the hand above a candy ``to estimate the distance of the object from the position of the fingertips''. In the same task it leans to the side to judge height and spacing from parallax.

For the agent, depth is a tool that it can pick up at once: a few sentences in the guide explain it. A VLA has to learn a new sensor from demonstrations that contain it.

\subsection{Feel: A Receipt After Every Motion}

A command describes what the agent wants. The receipt describes what happened: how far each hand, the feet, and the heading actually moved, how much distance to the target is still missing on each axis, why the motion ended, which joints are at their limits, and for each finger group whether it closed freely or met resistance.

All positions of hands and measured points use the same body-centered frame, so the agent can subtract one from the other and send the difference as the next command. The finger reading works as a simple sense of touch. For each finger $f$, the platform compares the measured closing angle $\theta_f$ with the angle $\theta_f^{\mathrm{free}}(c)$ that an empty hand reaches at the same grip command $c$:
\begin{equation}
\delta_f = \theta_f^{\mathrm{free}}(c) - \theta_f .
\end{equation}
A finger meets resistance when $\delta_f$ is at least 10 degrees. If this holds for the thumb and for a finger on the opposite side, the hand has something between them. If $\delta_f$ falls back close to zero at the same grip, the object is gone. Everything in the receipt comes from sensors that a real G1 carries: joint encoders, the inertial unit, and the head camera.

\subsection{One Exchange, Step by Step}

The start of the task in Figure~\ref{fig:teaser} shows how the three parts work together. The first image shows a drawer that is slightly open. The agent selects eight image points on the handle, the drawer front, and the table edge and measures them. The handle lies 327~mm in front of the ankles and 786~mm above them. The agent turns the right palm down, measures again to see how wide the gap behind the handle is, and sends \texttt{reach} with the right index fingertip to a point above that gap. The receipt says that the finger is 6~mm from the target. The agent lowers the finger by about 40~mm behind the handle and pulls with \texttt{right\_x}. The new images show that the drawer has followed the finger, so it keeps pulling. The next receipt shows that the hand is at the end of its range while the drawer is only partly open. The agent leaves the finger on the handle and takes one step backward, so that the whole body pulls.

The last step illustrates the principle of the platform. No rule says that walking can open a drawer. The agent knows from the receipt that the arm has no range left, knows that it has legs, and combines the two.

\subsection{Closing the Loop With a Command-Line Agent}

The agent runs in a standard command-line program. It gets the task instruction in one sentence and a short guide that explains the commands, the coordinate frame, and general habits of careful operation, such as comparing images before and after contact. The guide mentions no task of the benchmark, and it is identical for all 234 tasks (Appendix~A). The agent then calls the robot like any other tool. It writes a brief note on what it sees and why it acts, sends a command, and receives images and a receipt. The simulation waits while the agent thinks. It decides by itself when the task is finished and sends \texttt{stop}. It sees only its own camera, its body readings, and the history of the current episode.

\section{Experimental Setup}

\textbf{Benchmark.} LocoManiLab \citep{locomanilab} contains 234 tasks for a simulated Unitree G1 with two three-finger hands in MuJoCo \citep{mujoco}, with objects from RoboCasa \citep{robocasa} and offices from Holodeck \citep{holodeck}. The tasks take place in 13 scenes: kitchens, living rooms, bedrooms, bathrooms, and offices. There are 100 seen tasks, 123 unseen tasks in the same rooms, and 11 unseen tasks in new rooms. Following the benchmark, 102 tasks are \emph{atomic} and test one skill, such as opening a drawer or placing a cup. The other 132 are \emph{compositional} and combine two to four skills, often with walking in between.

\textbf{Agents.} We connect three off-the-shelf CLI agents to Agent2Body. GPT-6.3 Astra \citep{gpt63} and GPT-6.1 Terra \citep{gpt61} run in Codex \citep{codex} at maximum reasoning effort. DeepSeek-V4.1-Flash \citep{deepseekv41} runs in OpenCode \citep{opencode} at high reasoning effort on a single local server with four H200 GPUs through vLLM \citep{vllm}, and its guide also lists the typical reach and step lengths of the robot. The names Astra, Terra, and DeepSeek stand for these agents with RGB-D input. Astra-RGB is Astra with color images only: it has no depth or distance reading and judges space by the second way in Section~\ref{sec:see}.

\textbf{VLA baselines.} We use the checkpoints that LocoManiLab releases for XR-1 \citep{xr1}, DM0.5 \citep{dm05}, and GR00T N1.7 \citep{gr00t17}, called GR00T below, and train $\pi_{0.5}$ \citep{pi05} with the code and data of the benchmark. Each has one checkpoint for atomic tasks and one for compositional tasks, trained on 2,546 and 2,558 demonstrations of the seen tasks. They drive the same SONIC controller from the head camera and body readings. In our runs at the default length of the benchmark, XR-1 reaches 81.0\%, 28.5\%, and 9.1\% on the three splits, in line with the published 80.2\%, 25.2\%, and 8.2\%.

\textbf{Protocol.} Every method starts from the same initial state in each task and has one attempt. For every task we start a new agent, which receives no history, notes, or results from any other task. Success is decided by the official check of the benchmark. Because an agent moves in deliberate steps, all methods, including the VLAs, may use up to 12 times the default number of control steps. An agent must also succeed within 30 minutes of wall-clock time. The platform was frozen before the evaluation. We compare methods on the same tasks with the exact McNemar test \citep{mcnemar} and give 95\% Wilson intervals \citep{wilson}.\ifdefined\ispreprint\ Our code is at \href{https://github.com/yangong23/Agent2Body}{github.com/yangong23/Agent2Body}.\fi

\section{Results}

\subsection{The Agent Keeps Its Ability When the Task Changes}

\begin{table*}[t]
\caption{Tasks solved on LocoManiLab. All methods start from the same initial states. The VLAs are trained on demonstrations of the seen tasks. The agents have no robot training. Astra-RGB receives color images only, and the other agents receive RGB-D images.}
\label{tab:main}
\centering
\footnotesize
\begin{tabular}{@{}lcccccccc@{}}
\toprule
 & \multicolumn{2}{c}{Seen tasks} & \multicolumn{2}{c}{Unseen tasks} & \multicolumn{2}{c}{Unseen scenes} & \multicolumn{2}{c}{All tasks} \\
\cmidrule(lr){2-3}\cmidrule(lr){4-5}\cmidrule(lr){6-7}\cmidrule(l){8-9}
Method & solved / 100 & \% & solved / 123 & \% & solved / 11 & \% & solved / 234 & \% \\
\midrule
\multicolumn{9}{@{}l}{\emph{VLA models, trained on the seen tasks}} \\
XR-1 & \textbf{86} & \textbf{86.0} & 41 & 33.3 & 2 & 18.2 & 129 & 55.1 \\
DM0.5 & 83 & 83.0 & 30 & 24.4 & 3 & 27.3 & 116 & 49.6 \\
GR00T & 77 & 77.0 & 26 & 21.1 & 1 & 9.1 & 104 & 44.4 \\
$\pi_{0.5}$ & 70 & 70.0 & 23 & 18.7 & 3 & 27.3 & 96 & 41.0 \\
\midrule
\multicolumn{9}{@{}l}{\emph{CLI agents with Agent2Body (ours), no robot training}} \\
Astra (GPT-6.3) & 70 & 70.0 & \textbf{84} & \textbf{68.3} & \textbf{9} & \textbf{81.8} & \textbf{163} & \textbf{69.7} \\
Astra-RGB (GPT-6.3) & 62 & 62.0 & 61 & 49.6 & 7 & 63.6 & 130 & 55.6 \\
Terra (GPT-6.1) & 39 & 39.0 & 56 & 45.5 & 5 & 45.5 & 100 & 42.7 \\
DeepSeek (V4.1-Flash) & 35 & 35.0 & 34 & 27.6 & 3 & 27.3 & 72 & 30.8 \\
\bottomrule
\end{tabular}
\end{table*}

Table~\ref{tab:main} gives the main result. Over all 234 tasks, Astra solves 163 (69.7\%, interval 63.5 to 75.2). XR-1, the best VLA, solves 129 (55.1\%, interval 48.7 to 61.4). Astra solves 71 tasks that XR-1 does not, and XR-1 solves 37 that Astra does not ($p=0.001$).

The three splits explain the difference. On the seen tasks, the VLAs profit from thousands of demonstrations and XR-1 leads with 86.0\%. On the unseen tasks, all VLAs lose more than half of their success: XR-1 falls to 33.3\%, DM0.5 to 24.4\%, GR00T to 21.1\%, and $\pi_{0.5}$ to 18.7\%. $\pi_{0.5}$ makes the contrast clear. It solves 70 seen tasks, exactly as many as Astra, and 23 unseen tasks against 84. Astra is at 70.0\% on seen tasks and at 68.3\% on unseen tasks. For an agent, the two splits are the same kind of problem, since every task is new to it. On unseen tasks Astra solves twice as many as XR-1, with 53 tasks solved only by Astra and 10 only by XR-1 ($p=3\times10^{-8}$). In the unseen scenes, Astra solves 9 of 11 tasks (81.8\%) and the best VLA solves 3 (27.3\%).

Terra shows the same pattern at a lower level. It reaches 39.0\% on seen tasks and 45.5\% on unseen tasks, where it is ahead of every VLA. DeepSeek moves from 35.0\% to 27.6\%, a small change next to the VLAs, which lose more than 50 points each. Holding the level from seen to unseen tasks is thus a property of the approach and not of one model.

\subsection{The Lead Grows on Compositional Tasks}

\begin{figure}[t]
\centering
\includegraphics[width=\columnwidth]{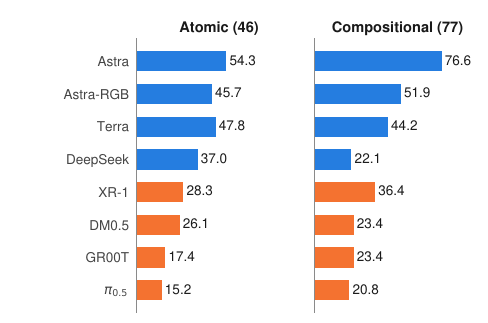}
\caption{Success rate (\%) on unseen tasks. Astra is strongest on compositional tasks.}
\label{fig:steps}
\end{figure}

A compositional task asks the robot to walk to a place and act there, to open something and close it again, or to move one object after another. Figure~\ref{fig:steps} separates the unseen tasks by this property. On atomic tasks Astra solves 54.3\% and XR-1 28.3\%. On compositional tasks Astra solves 76.6\% and XR-1 36.4\%. Astra-RGB solves 45.7\% and 51.9\%. Here the agent profits from what a language model does well: it keeps the full instruction in mind, checks that one stage is complete before it begins the next, and picks a new position for each stage.

The step from Terra to Astra underlines this. They are close on atomic tasks, with 22 and 25 of 46 solved, but on compositional tasks Terra solves 34 of 77 and Astra 59.

\subsection{Tasks Beyond the Reach of the VLAs}

\begin{figure}[t]
\centering
\includegraphics[width=\columnwidth]{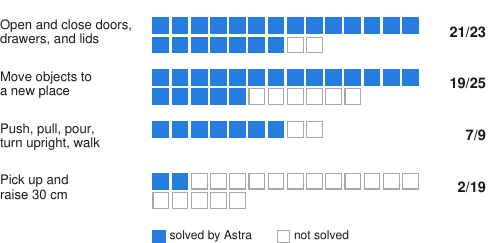}
\caption{The 76 tasks from the unseen splits that all four VLAs fail. Each square is one task. Astra solves 49 of them.}
\label{fig:beyond}
\end{figure}

Of the 134 tasks in the two unseen splits, 76 are solved by none of the four VLAs. Astra solves 49 of these (64\%), and Figure~\ref{fig:beyond} groups them by what the robot has to do. The agent is most reliable with doors, drawers, and lids, where it solves 21 of 23. It also moves objects to new places in 19 of 25 tasks, for example taking an apple out of a drawer, placing a frying pan on the stove, or carrying a drink to a bin.

The remaining group asks the robot to pick up an object and raise it, and it has a clear pattern. In 13 of the 17 unsolved cases, the agent has the object in its hands and has raised it when it stops. The benchmark counts a lift only when the object rises by 30~cm and stays there for one second, and most instructions, such as ``pick up the spray bottle'', do not mention a height. The agent lifts the object clear of its support, sees that it is held, and reports that it is done. Both solved cases are among the three whose instruction states the height, 0.3 meters. Putting such a requirement into words is a simple way to pass this on to an agent that acts on language.

\subsection{The Agent Uses the Whole Body}

\begin{figure*}[t]
\centering
\includegraphics[width=\textwidth]{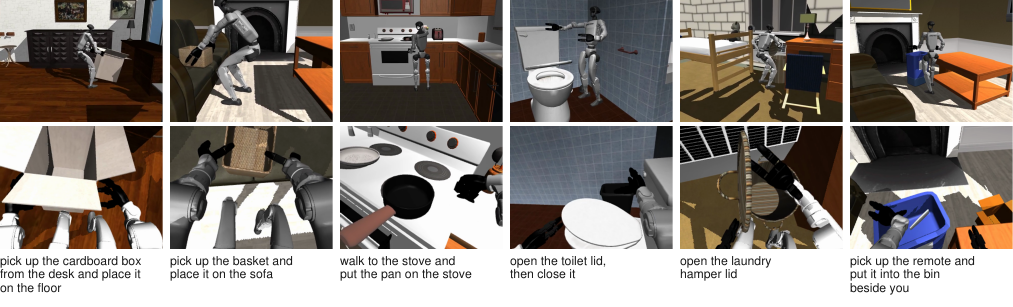}
\caption{Six of the 49 tasks that Astra solves and none of the VLAs does. Top: outside view. Bottom: head camera of the robot at the same moment.}
\label{fig:gallery}
\end{figure*}

A humanoid is useful because legs, trunk, and hands work together, and the agent makes use of this. Over the 234 tasks, Astra sends 8,812 motion commands. Of these, 55\% adjust the hands, 11\% reach for a 3D point, 11\% walk, turn, or sidestep, and 19\% change the posture or move the trunk and head. In 135 tasks the agent uses all four kinds of motion, and in 204 tasks at least three. Figure~\ref{fig:gallery} gives examples: it lowers its body to put a large box on the floor, bends over a sofa with a basket between both hands, and walks to a stove to set down a pan.

The agent also looks before it moves. In a median episode it measures 12 times, usually several points at once. Two thirds of all walking, turning, and sidestep commands are followed directly by a new measurement, and half of all reaches come directly after one. This order is the agent's own choice.

\subsection{The Agent Notices and Repairs Its Own Mistakes}

\begin{figure*}[t]
\centering
\includegraphics[width=\textwidth]{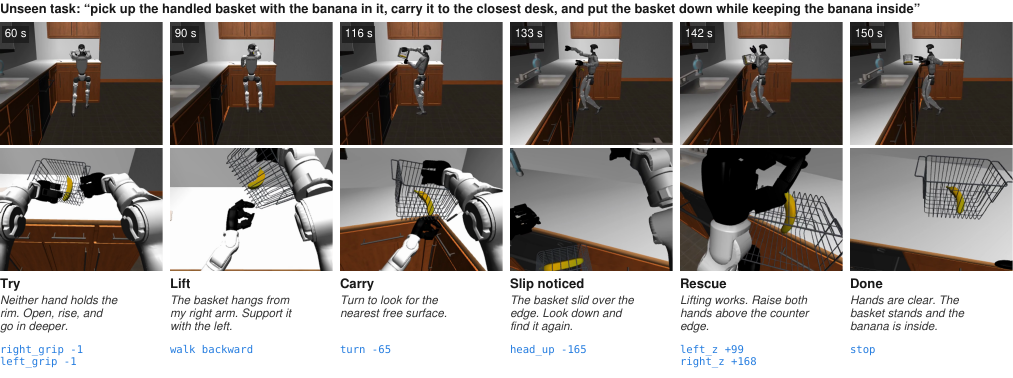}
\caption{\textbf{A recovery without outside help.} The agent carries the basket to a free surface and lets go. The basket slides over the edge. The agent looks down, finds it, brings both hands under it, lifts it back over the edge, pushes it to a safe place, and checks the result before it stops. No VLA in our evaluation completes this unseen task. Notes are shortened, and times are robot time.}
\label{fig:recovery}
\end{figure*}

When the agent changes its approach because the last motion did not work, it marks the command as a correction and writes down the reason. Among the 163 successes of Astra, 113 (69\%) contain at least one such correction, with 420 corrections in total. Success therefore does not depend on a perfect first try.

The reasons show how the agent uses the receipt. Typical notes are ``the arm alone has stopped moving forward'', ``the finger is blocked by the edge of the cabinet'', ``the wrist turn moved the grasp back by 10~cm'', and ``the left hand has reached its limit''. Each of them starts from a number or a contact reading that an image alone would not give.

Figure~\ref{fig:recovery} shows a longer case. The agent first tries to grip the rim of a basket with both hands, finds that the fingers have closed on nothing, and changes to lifting the basket on its forearm and fist. After it has put the basket down, the basket slides over the edge, and the agent brings it back. None of these steps was foreseen in the platform or in the guide.

\subsection{What the Ability Builds On}

\begin{table}[t]
\caption{Paired comparisons on the 123 unseen tasks. ``Only A'' counts tasks solved by A and not by B.}
\label{tab:paired}
\centering
\scriptsize
\begin{tabular}{@{}lccccc@{}}
\toprule
A vs.\ B & A & B & Only A & Only B & $p$ \\
\midrule
Astra vs.\ XR-1 & 84 & 41 & 53 & 10 & $3\times10^{-8}$ \\
Astra-RGB vs.\ XR-1 & 61 & 41 & 39 & 19 & 0.012 \\
Terra vs.\ XR-1 & 56 & 41 & 32 & 17 & 0.044 \\
\midrule
Astra vs.\ Terra & 84 & 56 & 37 & 9 & $4\times10^{-5}$ \\
Astra vs.\ Astra-RGB & 84 & 61 & 29 & 6 & $1\times10^{-4}$ \\
Current vs.\ earlier platform & 84 & 85 & 9 & 10 & 1.0 \\
\bottomrule
\end{tabular}
\end{table}

\textbf{A stronger model is a better operator.} Changing only the language model from Terra to Astra raises the number of solved unseen tasks from 56 to 84 (Table~\ref{tab:paired}). The platform, the guide, and the robot stay the same. Advances in LLM agents carry over to the robot without any retraining.

\textbf{Distance matters, and RGB alone goes a long way.} Astra-RGB solves 61 unseen tasks, which is still 20 more than XR-1 ($p=0.012$). Depth adds another 23. The agent uses distances to bring a finger behind a handle or to stop a hand just above a table.

\textbf{An open-weight model can do it locally.} DeepSeek, running on one local server, solves 34 of 123 unseen tasks. This places a model that has never been trained on robot data at the level of the VLAs DM0.5, GR00T, and $\pi_{0.5}$, which solve 30, 26, and 23 after training on the benchmark. It also solves 14 of the 76 tasks in Figure~\ref{fig:beyond} that none of the VLAs can do. This matters for robots in homes and workplaces: camera images stay on site, the robot does not depend on an internet connection, and the model can be inspected and trained further.

\textbf{The result repeats.} We ran all 123 unseen tasks twice with Astra, from the same initial states but in independent sessions, once with an earlier version of the platform and once with the final version. The two runs solve 85 and 84 tasks and agree on 104 of 123.

\textbf{Pace.} A successful Astra episode has a median of 29 motion commands and takes a median of 37 seconds of robot time to reach success and 5 minutes of total time, including all reasoning.

\section{Discussion and Conclusion}

Robot learning has mostly taught robots one task at a time. We take an agent that already understands tasks and give it a body that it can operate. With Agent2Body, an unmodified CLI agent solves 163 of 234 humanoid tasks and performs as well on unseen tasks as on seen ones.

The two approaches fit together well. A VLA is fast and precise on the tasks it was trained for. An agent brings understanding, planning, and recovery to tasks that are new. A natural next step is to let a language model practice with this platform until its operation becomes as fluent as that of a trained policy, while it keeps its ability to handle anything it can understand. Our experiments use simulation that waits while the agent reasons. All readings of the platform are available on a real G1, which makes the step to hardware a direct continuation of this work.

The broader message is simple. LLM agents do not have to stay in software. They already know a great deal about what to do in a home, and given a body that they can move, see with, and feel, they can start doing it. One agent could then work in both worlds: look up a recipe, open the cupboard to see what is missing, and order the rest.

\section*{Impact Statement}

This paper aims to advance machine learning and robotics. LLM agents that operate humanoid robots could help with household work and assist people with limited mobility. A robot that moves near people also needs safeguards that do not depend on the language model, such as limits on speed and force, supervised operation, and an emergency stop. All experiments in this paper were done in simulation.



\bibliography{refs}
\bibliographystyle{icml2027}

\newpage
\appendix
\onecolumn

\section{Operating Guide}

This appendix gives the content of the guide that the agent receives before every task. It is the same for all 234 tasks. Astra-RGB receives the same text, but the sentences on measured points are replaced by: ``The camera gives color images only. The finger positions come from the joints, and you estimate the position of the target from the image.'' A separate page lists the syntax of the commands in Table~\ref{tab:commands}.

\begin{quote}
\small
You operate the robot through its head camera and its own body readings. First read the full instruction and work out what change should finally be visible. For a task with several steps, remember which results are confirmed and which are still open. You decide where to look, where to stand, which hand to use, how to move, and when to finish.

The simulation pauses while you think. Before each action, decide what change would show that it worked. After the action, judge the next step from the images and the measured displacement. You may correct yourself within the episode. Rely only on the current instruction and on what you observe in this episode. New evidence can overturn any earlier guess.

\textbf{Looking.} \emph{At rest}, look at the latest full image and find the target, the supporting surface, both hands, and obstacles on the way. Enlarge the image when details are unclear. If the target is not visible, change the view, lean, or turn in steps, and look again each time. \emph{While walking}, compare the images at the start, at the release of the stick, and after stopping. The body may keep moving after the release. \emph{In contact}, choose the images that show the change best. For example, compare before contact, after closing the fingers, and after a short test lift, and watch how the object moves relative to the hand and the background. If the hand hides the object, or the object tilts or seems to slip, look at several consecutive frames around that moment.

\textbf{Judging space.} Positions are measured from the midpoint between the ankles, in the order forward, left, up, in millimeters. A measured point is the visible surface at that pixel. Fingers, edges, or the background may cover the place you want to measure. Measure the target, nearby edges, and the supporting surface separately to estimate thickness, places to touch, and the space the hand must pass through. Consider whether the palm fits and where the fingertips sweep when they close. Check key positions again after any change of posture or place.

\textbf{Operating and correcting.} \emph{Reaching}: decide whether the grasp center, a fingertip, or the wrist should arrive at the target. The target stays fixed during the reach. If the object has been pushed, locate it again. By default only the arm moves, and you may ask the body to help. \emph{Fine adjustment}: you can change several directions of one hand at once, or use both hands together. Body motion also carries the other hand, so watch what it might sweep. \emph{Checking the actual motion}: the setting of a control and the real displacement of the hand can differ a lot. Target minus actual position gives the remaining direction and distance. If you increase a command and the hand hardly moves, find out whether it is still following, at its limit, blocked, or in an unsuitable posture, and change the view, wrist, posture, standing place, or approach accordingly. \emph{Judging a grasp}: thumb and fingers that both meet resistance may also be holding the edge of a table. Combine this with whether the object moves with the hand and leaves its support. If the grip setting is unchanged but the fingers return close to the empty-hand shape, check whether the object was lost.

Before you finish, go through the full instruction again and check object, order, position, and orientation. When the object must be released, observe whether the result holds after you let go and withdraw the hand. If the evidence is not sufficient, wait, change the view, or measure again. End the episode when the goal is confirmed, or when there is repeatedly no progress and you have no new idea.
\end{quote}

\section{Atomic and Compositional Tasks}

Table~\ref{tab:kind} splits the results of Table~\ref{tab:main} into atomic and compositional tasks.

\begin{table}[h]
\caption{Tasks solved, by split and task type.}
\label{tab:kind}
\centering
\small
\begin{tabular}{@{}lcccccc@{}}
\toprule
 & \multicolumn{2}{c}{Seen tasks} & \multicolumn{2}{c}{Unseen tasks} & \multicolumn{2}{c}{Unseen scenes} \\
\cmidrule(lr){2-3}\cmidrule(lr){4-5}\cmidrule(l){6-7}
Method & atomic / 50 & comp. / 50 & atomic / 46 & comp. / 77 & atomic / 6 & comp. / 5 \\
\midrule
XR-1 & 45 & 41 & 13 & 28 & 1 & 1 \\
DM0.5 & 44 & 39 & 12 & 18 & 1 & 2 \\
GR00T & 41 & 36 & 8 & 18 & 1 & 0 \\
$\pi_{0.5}$ & 45 & 25 & 7 & 16 & 1 & 2 \\
\midrule
Astra & 40 & 30 & 25 & 59 & 6 & 3 \\
Astra-RGB & 38 & 24 & 21 & 40 & 4 & 3 \\
Terra & 31 & 8 & 22 & 34 & 4 & 1 \\
DeepSeek & 28 & 7 & 17 & 17 & 2 & 1 \\
\bottomrule
\end{tabular}
\end{table}

\section{Example of an Episode}

Table~\ref{tab:episode} follows the agent through the task in Figure~\ref{fig:teaser}: the command it sends and the note it writes with it. The full episode has 100 motion commands and lasts 132 seconds of robot time.

\begin{table}[h]
\caption{Selected steps of the task ``open the drawer, take out the apple, and place it on the table''.}
\label{tab:episode}
\centering
\small
\begin{tabular}{@{}rll@{}}
\toprule
Time & Command & Note of the agent \\
\midrule
0.5 s & \texttt{measure} 8 image points & measure the handle, the drawer front, and the table edge, plan the pull \\
2.4 s & \texttt{reach} index\_pad 344 $-$19 813 & move the right index finger above the handle \\
4.2 s & \texttt{reach} index\_pad 351 $-$18 771 & lower the finger behind the handle \\
6.1 s & \texttt{right\_x} $-$110 & the drawer follows the finger by about 45 mm, keep pulling to expose the apple \\
7.6 s & \texttt{walk} backward & the hand is at its limit, keep the finger on the handle and step back \\
111.1 s & \texttt{left\_grip} 0.41 & both long fingers feel force, close and check whether the thumb feels it too \\
112.5 s & \texttt{left\_z} 134 & the grasp is in the middle of the opening, lift the apple over the front \\
118.4 s & \texttt{bend} 125 & the arm is at its limit, bend forward to bring the apple over the table \\
125.7 s & \texttt{left\_grip} $-$0.34 & loosen the grip and let the apple settle on the table \\
132.2 s & \texttt{stop} & the apple is stable after release and the drawer stays open \\
\bottomrule
\end{tabular}
\end{table}

\section{Results for Every Task}

Table~\ref{tab:tasks} lists all 234 tasks with their instructions and shows which methods solve them.

\scriptsize
\begin{longtable}{@{}lp{6.9cm}cccccccc@{}}
\caption{Solved tasks for each method.}\label{tab:tasks}\\
\toprule
ID & Instruction & Astra & Astra-RGB & Terra & DeepSeek & XR-1 & DM0.5 & GR00T & $\pi_{0.5}$ \\
\midrule
\endfirsthead
\toprule
ID & Instruction & Astra & Astra-RGB & Terra & DeepSeek & XR-1 & DM0.5 & GR00T & $\pi_{0.5}$ \\
\midrule
\endhead
\bottomrule
\endfoot
\multicolumn{10}{@{}l}{\emph{Seen tasks}} \\
E001 & walk to the desk & $\checkmark$ & $\checkmark$ & $\checkmark$ & $\checkmark$ & $\checkmark$ & $\checkmark$ & $\checkmark$ & $\checkmark$ \\
E002 & Close the dresser drawer closest to the desk & $\checkmark$ & $\checkmark$ &  & $\checkmark$ & $\checkmark$ & $\checkmark$ & $\checkmark$ & $\checkmark$ \\
E003 & close the laptop lid in front of you & $\checkmark$ &  & $\checkmark$ &  &  & $\checkmark$ & $\checkmark$ & $\checkmark$ \\
E004 & put the lid back on the jar & $\checkmark$ &  &  &  & $\checkmark$ &  &  &  \\
E005 & move the glass cup to the center &  & $\checkmark$ &  &  & $\checkmark$ & $\checkmark$ & $\checkmark$ &  \\
E006 & move the glass cup to either robot-side desk corner & $\checkmark$ & $\checkmark$ &  & $\checkmark$ & $\checkmark$ & $\checkmark$ & $\checkmark$ &  \\
E007 & Open the dresser drawer closest to the desk & $\checkmark$ & $\checkmark$ &  & $\checkmark$ & $\checkmark$ & $\checkmark$ & $\checkmark$ & $\checkmark$ \\
E008 & open the laptop lid in front of you &  &  &  & $\checkmark$ &  & $\checkmark$ & $\checkmark$ & $\checkmark$ \\
E009 & remove the lid from the jar & $\checkmark$ & $\checkmark$ & $\checkmark$ &  & $\checkmark$ &  & $\checkmark$ & $\checkmark$ \\
E010 & pick up the closed book from the side table by the window and lift it &  &  &  &  & $\checkmark$ & $\checkmark$ & $\checkmark$ & $\checkmark$ \\
E011 & walk over to the toilet and stand next to it & $\checkmark$ & $\checkmark$ & $\checkmark$ & $\checkmark$ &  & $\checkmark$ & $\checkmark$ & $\checkmark$ \\
E012 & close the bathroom cabinet door & $\checkmark$ & $\checkmark$ & $\checkmark$ &  & $\checkmark$ & $\checkmark$ & $\checkmark$ & $\checkmark$ \\
E013 & crouch slightly and close the lower bathroom drawer & $\checkmark$ & $\checkmark$ & $\checkmark$ & $\checkmark$ & $\checkmark$ & $\checkmark$ & $\checkmark$ & $\checkmark$ \\
E014 & close the shower door & $\checkmark$ & $\checkmark$ & $\checkmark$ & $\checkmark$ & $\checkmark$ & $\checkmark$ & $\checkmark$ & $\checkmark$ \\
E015 & pick up the scrub brush &  &  &  &  & $\checkmark$ & $\checkmark$ &  & $\checkmark$ \\
E016 & pick up the soap bottle &  &  &  &  & $\checkmark$ & $\checkmark$ & $\checkmark$ & $\checkmark$ \\
E017 & open the bathroom cabinet door halfway &  & $\checkmark$ & $\checkmark$ &  & $\checkmark$ & $\checkmark$ & $\checkmark$ & $\checkmark$ \\
E018 & crouch slightly and open the lower bathroom drawer & $\checkmark$ & $\checkmark$ & $\checkmark$ &  & $\checkmark$ & $\checkmark$ & $\checkmark$ & $\checkmark$ \\
E019 & open the shower door & $\checkmark$ & $\checkmark$ &  & $\checkmark$ & $\checkmark$ & $\checkmark$ & $\checkmark$ & $\checkmark$ \\
E020 & pick up the sponge from the bathtub rim and put it in the bathtub & $\checkmark$ & $\checkmark$ & $\checkmark$ &  & $\checkmark$ & $\checkmark$ &  & $\checkmark$ \\
E021 & walk to the bed & $\checkmark$ & $\checkmark$ & $\checkmark$ & $\checkmark$ & $\checkmark$ & $\checkmark$ & $\checkmark$ & $\checkmark$ \\
E022 & put the boxed food in the basket & $\checkmark$ & $\checkmark$ &  & $\checkmark$ & $\checkmark$ & $\checkmark$ & $\checkmark$ & $\checkmark$ \\
E023 & put the can in the basket & $\checkmark$ &  & $\checkmark$ &  & $\checkmark$ & $\checkmark$ & $\checkmark$ & $\checkmark$ \\
E024 & close the outer flap of the floor box &  & $\checkmark$ &  & $\checkmark$ & $\checkmark$ & $\checkmark$ &  & $\checkmark$ \\
E025 & close the opposite bedside drawer & $\checkmark$ & $\checkmark$ & $\checkmark$ &  & $\checkmark$ & $\checkmark$ & $\checkmark$ & $\checkmark$ \\
E026 & close the laptop lid & $\checkmark$ & $\checkmark$ & $\checkmark$ & $\checkmark$ & $\checkmark$ & $\checkmark$ & $\checkmark$ & $\checkmark$ \\
E027 & pick up the basket from the low bedroom stool &  &  &  &  & $\checkmark$ & $\checkmark$ & $\checkmark$ & $\checkmark$ \\
E028 & open the outer flap of the floor box & $\checkmark$ & $\checkmark$ & $\checkmark$ & $\checkmark$ & $\checkmark$ & $\checkmark$ & $\checkmark$ & $\checkmark$ \\
E029 & open the opposite bedside drawer &  &  &  &  & $\checkmark$ &  & $\checkmark$ & $\checkmark$ \\
E030 & open the laptop lid & $\checkmark$ & $\checkmark$ & $\checkmark$ &  & $\checkmark$ & $\checkmark$ & $\checkmark$ & $\checkmark$ \\
E031 & put the apple into the box & $\checkmark$ & $\checkmark$ & $\checkmark$ & $\checkmark$ & $\checkmark$ &  & $\checkmark$ &  \\
E032 & walk over to the fridge and stand next to it & $\checkmark$ & $\checkmark$ & $\checkmark$ & $\checkmark$ &  & $\checkmark$ & $\checkmark$ & $\checkmark$ \\
E033 & bend down and put the apple on the plate on the low table & $\checkmark$ & $\checkmark$ &  &  &  &  &  &  \\
E034 & put the bread on the plate on the table & $\checkmark$ & $\checkmark$ &  & $\checkmark$ & $\checkmark$ &  &  & $\checkmark$ \\
E035 & close the cabinet door in front of you & $\checkmark$ & $\checkmark$ & $\checkmark$ & $\checkmark$ & $\checkmark$ & $\checkmark$ & $\checkmark$ & $\checkmark$ \\
E036 & close the drawer in front of you & $\checkmark$ & $\checkmark$ & $\checkmark$ & $\checkmark$ & $\checkmark$ & $\checkmark$ & $\checkmark$ & $\checkmark$ \\
E037 & close the fridge door in front of you & $\checkmark$ & $\checkmark$ & $\checkmark$ & $\checkmark$ & $\checkmark$ & $\checkmark$ & $\checkmark$ & $\checkmark$ \\
E038 & pick up the cup beside the sink and put it into the sink & $\checkmark$ & $\checkmark$ & $\checkmark$ &  & $\checkmark$ & $\checkmark$ & $\checkmark$ & $\checkmark$ \\
E039 & open the cabinet door in front of you & $\checkmark$ & $\checkmark$ &  &  & $\checkmark$ & $\checkmark$ & $\checkmark$ & $\checkmark$ \\
E040 & open the drawer in front of you & $\checkmark$ & $\checkmark$ & $\checkmark$ & $\checkmark$ & $\checkmark$ & $\checkmark$ & $\checkmark$ & $\checkmark$ \\
E041 & open the fridge door in front of you & $\checkmark$ & $\checkmark$ & $\checkmark$ & $\checkmark$ & $\checkmark$ & $\checkmark$ & $\checkmark$ & $\checkmark$ \\
E042 & walk over to the sofa and stand next to it & $\checkmark$ & $\checkmark$ & $\checkmark$ & $\checkmark$ & $\checkmark$ & $\checkmark$ & $\checkmark$ & $\checkmark$ \\
E043 & pick up the book and place it in the basket & $\checkmark$ &  & $\checkmark$ &  & $\checkmark$ & $\checkmark$ & $\checkmark$ & $\checkmark$ \\
E044 & pick up the candle and place it in the basket & $\checkmark$ &  &  & $\checkmark$ & $\checkmark$ & $\checkmark$ &  & $\checkmark$ \\
E045 & close the box flap & $\checkmark$ & $\checkmark$ & $\checkmark$ & $\checkmark$ & $\checkmark$ & $\checkmark$ & $\checkmark$ & $\checkmark$ \\
E046 & close the drawer in front of you & $\checkmark$ & $\checkmark$ & $\checkmark$ & $\checkmark$ & $\checkmark$ & $\checkmark$ & $\checkmark$ & $\checkmark$ \\
E047 & close the laptop lid in front of you & $\checkmark$ & $\checkmark$ & $\checkmark$ & $\checkmark$ & $\checkmark$ & $\checkmark$ & $\checkmark$ & $\checkmark$ \\
E048 & open the box flap &  & $\checkmark$ & $\checkmark$ &  & $\checkmark$ & $\checkmark$ &  & $\checkmark$ \\
E049 & open the drawer in front of you & $\checkmark$ &  & $\checkmark$ &  & $\checkmark$ & $\checkmark$ &  & $\checkmark$ \\
E050 & open the laptop lid in front of you & $\checkmark$ & $\checkmark$ &  & $\checkmark$ & $\checkmark$ & $\checkmark$ & $\checkmark$ & $\checkmark$ \\
E051 & walk to the desk, put the ice cube in the cup, place the cup on the placemat, then pick up that glass cup &  &  &  &  & $\checkmark$ &  & $\checkmark$ &  \\
E052 & walk to the desk, close the laptop, then move the glass cup to a corner & $\checkmark$ & $\checkmark$ &  &  & $\checkmark$ & $\checkmark$ &  & $\checkmark$ \\
E053 & walk to the desk, then open the jar & $\checkmark$ & $\checkmark$ & $\checkmark$ & $\checkmark$ & $\checkmark$ & $\checkmark$ & $\checkmark$ & $\checkmark$ \\
E054 & walk to the desk, then pull the chair out from under it & $\checkmark$ &  & $\checkmark$ & $\checkmark$ & $\checkmark$ & $\checkmark$ & $\checkmark$ & $\checkmark$ \\
E055 & walk to the trash can, then pick up the cardboard box from the floor &  &  &  &  & $\checkmark$ & $\checkmark$ & $\checkmark$ &  \\
E056 & walk to the rightmost window, walk to the desk, then pick up the glass cup &  &  &  &  & $\checkmark$ & $\checkmark$ & $\checkmark$ & $\checkmark$ \\
E057 & put the ice cube in the cup, then move the cup onto the placemat & $\checkmark$ & $\checkmark$ &  &  & $\checkmark$ & $\checkmark$ &  &  \\
E058 & open the dresser drawer, take out the tissue box, then place it on the desk &  &  &  &  & $\checkmark$ & $\checkmark$ &  &  \\
E059 & remove the jar lid, put the sugar cube into the jar, then put the lid back on & $\checkmark$ &  &  &  &  &  &  &  \\
E060 & pick up the empty bottle from the side table and throw it into the trash can & $\checkmark$ &  &  &  & $\checkmark$ & $\checkmark$ & $\checkmark$ &  \\
E061 & walk to the garbage can, then put the toilet-paper roll inside &  &  & $\checkmark$ &  & $\checkmark$ & $\checkmark$ & $\checkmark$ &  \\
E062 & walk to the sink cabinet, then close its door & $\checkmark$ & $\checkmark$ & $\checkmark$ &  & $\checkmark$ & $\checkmark$ & $\checkmark$ &  \\
E063 & walk to the sink, then pick up the scrub brush &  &  &  &  & $\checkmark$ &  &  &  \\
E064 & walk to the sink cabinet, then open its door halfway & $\checkmark$ & $\checkmark$ &  &  &  & $\checkmark$ & $\checkmark$ & $\checkmark$ \\
E065 & walk to the toilet, open its lid, then pick up the scrub brush &  &  &  &  & $\checkmark$ & $\checkmark$ & $\checkmark$ &  \\
E066 & close the lower bathroom drawer, then open it & $\checkmark$ &  & $\checkmark$ &  & $\checkmark$ & $\checkmark$ & $\checkmark$ & $\checkmark$ \\
E067 & close the toilet lid, walk to the sink, then pick up the soap bottle &  &  &  &  &  & $\checkmark$ & $\checkmark$ &  \\
E068 & walk to the bathtub, stand the soap bottle upright, then put the sponge in the bathtub & $\checkmark$ & $\checkmark$ &  &  & $\checkmark$ & $\checkmark$ &  &  \\
E069 & open the second drawer from the top, take out the toilet-paper roll, then close that drawer & $\checkmark$ &  &  &  & $\checkmark$ & $\checkmark$ & $\checkmark$ &  \\
E070 & put the bar of soap on the lowest shelf, stand the soap bottle upright, then put the sponge in the bathtub & $\checkmark$ &  &  &  &  &  &  &  \\
E071 & walk to the desk and close the laptop & $\checkmark$ & $\checkmark$ &  & $\checkmark$ & $\checkmark$ & $\checkmark$ & $\checkmark$ & $\checkmark$ \\
E072 & walk to the desk and put the can in the basket & $\checkmark$ & $\checkmark$ &  & $\checkmark$ & $\checkmark$ & $\checkmark$ & $\checkmark$ & $\checkmark$ \\
E073 & Approach the desk, put the can in the basket, then put the boxed food in the same basket & $\checkmark$ &  &  &  & $\checkmark$ & $\checkmark$ & $\checkmark$ &  \\
E074 & Approach the desk, put the mug in the basket, then close the laptop &  & $\checkmark$ &  &  & $\checkmark$ & $\checkmark$ &  &  \\
E075 & walk to the cardboard box on the floor and close its flap &  &  &  &  &  &  &  &  \\
E076 & approach the laundry hamper, close its lid, then walk over to the desk, keeping the lid closed &  &  &  &  & $\checkmark$ & $\checkmark$ & $\checkmark$ & $\checkmark$ \\
E077 & walk to the safe and open its door & $\checkmark$ & $\checkmark$ & $\checkmark$ &  & $\checkmark$ & $\checkmark$ & $\checkmark$ &  \\
E078 & close the laptop, approach the bed, then close the top bedside drawer & $\checkmark$ & $\checkmark$ &  &  & $\checkmark$ & $\checkmark$ & $\checkmark$ & $\checkmark$ \\
E079 & open the box flap, then close it & $\checkmark$ & $\checkmark$ &  &  & $\checkmark$ &  &  & $\checkmark$ \\
E080 & open the laundry hamper lid, then close it & $\checkmark$ & $\checkmark$ &  &  & $\checkmark$ & $\checkmark$ & $\checkmark$ & $\checkmark$ \\
E081 & pick the apple from the plate, put the apple on the table, and put the banana on the plate & $\checkmark$ &  &  &  &  &  & $\checkmark$ &  \\
E082 & take the apple from the table, put it inside the open cabinet, then close the cabinet &  & $\checkmark$ &  &  & $\checkmark$ & $\checkmark$ & $\checkmark$ & $\checkmark$ \\
E083 & walk to the cabinet, open its door, then close the same door & $\checkmark$ & $\checkmark$ &  &  & $\checkmark$ & $\checkmark$ & $\checkmark$ & $\checkmark$ \\
E084 & walk to the fridge from far away and open the fridge door &  &  &  & $\checkmark$ & $\checkmark$ & $\checkmark$ & $\checkmark$ & $\checkmark$ \\
E085 & walk to the sink and put the bowl into the sink &  &  & $\checkmark$ &  & $\checkmark$ & $\checkmark$ & $\checkmark$ &  \\
E086 & walk to the table, then lift the apple &  &  &  &  & $\checkmark$ & $\checkmark$ & $\checkmark$ &  \\
E087 & crouch down, close the microwave on the low table, then open its door & $\checkmark$ & $\checkmark$ &  &  & $\checkmark$ & $\checkmark$ & $\checkmark$ & $\checkmark$ \\
E088 & open the drawer in front of you, put the apple inside, then close the drawer & $\checkmark$ &  &  &  & $\checkmark$ & $\checkmark$ &  & $\checkmark$ \\
E089 & open the drawer, take out the apple, turn around in place, and drop the apple into the trash can behind you &  & $\checkmark$ &  &  & $\checkmark$ & $\checkmark$ & $\checkmark$ &  \\
E090 & walk to the table, then lift the dumbbell by 30 cm &  & $\checkmark$ &  &  & $\checkmark$ &  & $\checkmark$ & $\checkmark$ \\
E091 & walk to the table, then lift the statue by 30 cm &  &  &  &  & $\checkmark$ & $\checkmark$ & $\checkmark$ & $\checkmark$ \\
E092 & walk to the table, then put the book into the basket on the table & $\checkmark$ &  &  & $\checkmark$ &  &  &  &  \\
E093 & walk to the table, then put the remote control into the basket on the table & $\checkmark$ & $\checkmark$ &  &  &  & $\checkmark$ & $\checkmark$ & $\checkmark$ \\
E094 & pick up the dumbbell and place it on the sofa & $\checkmark$ & $\checkmark$ &  &  &  &  &  &  \\
E095 & pick up the apple from the top of the dresser, open its lower-left drawer, put the apple inside, and close the drawer &  &  &  &  & $\checkmark$ & $\checkmark$ & $\checkmark$ & $\checkmark$ \\
E096 & put the candle and statue into the basket & $\checkmark$ & $\checkmark$ & $\checkmark$ &  & $\checkmark$ &  &  & $\checkmark$ \\
E097 & walk to the drawer and close it & $\checkmark$ & $\checkmark$ &  & $\checkmark$ & $\checkmark$ & $\checkmark$ & $\checkmark$ & $\checkmark$ \\
E098 & walk to the drawer, open it to at least 80\%, then close it to at most 20\% & $\checkmark$ & $\checkmark$ &  &  & $\checkmark$ & $\checkmark$ & $\checkmark$ &  \\
E099 & walk to the lower-left drawer of the dresser, then crouch down and open it &  &  &  &  & $\checkmark$ & $\checkmark$ & $\checkmark$ & $\checkmark$ \\
E100 & walk to the table, then put the can into the basket & $\checkmark$ & $\checkmark$ &  &  & $\checkmark$ & $\checkmark$ & $\checkmark$ & $\checkmark$ \\
\multicolumn{10}{@{}l}{\emph{Unseen tasks}} \\
T001 & pick up an ice cube and put it into the glass cup & $\checkmark$ & $\checkmark$ &  &  &  &  &  &  \\
T002 & pick up the cardboard box from the floor and lift it &  &  &  &  &  &  &  &  \\
T003 & pick up the glass cup from the desk and lift it &  &  &  &  &  &  &  &  \\
T004 & pick up the cardboard box and place it on the desk &  &  &  &  &  &  &  &  \\
T005 & pick up the cardboard box from the desk and place it on the floor & $\checkmark$ & $\checkmark$ & $\checkmark$ &  &  &  &  &  \\
T006 & pick up the cup from the desk and place it on the placemat & $\checkmark$ & $\checkmark$ & $\checkmark$ & $\checkmark$ & $\checkmark$ &  &  &  \\
T007 & pull the black office chair out from under the desk &  & $\checkmark$ & $\checkmark$ & $\checkmark$ &  &  &  &  \\
T008 & pick up the enlarged sugar cube and place it inside the open jar & $\checkmark$ &  &  &  &  &  &  &  \\
T009 & Take the tissue box out of the open drawer &  &  &  &  &  &  &  &  \\
T010 & close the toilet lid & $\checkmark$ & $\checkmark$ & $\checkmark$ & $\checkmark$ & $\checkmark$ & $\checkmark$ & $\checkmark$ & $\checkmark$ \\
T011 & pick up the bathroom candle from the low floor-standing stool &  &  &  &  &  &  &  &  \\
T012 & pick up the spray bottle &  &  &  &  &  &  &  &  \\
T013 & pick up the toilet paper roll &  &  &  &  &  &  &  &  \\
T014 & open the toilet lid & $\checkmark$ & $\checkmark$ &  & $\checkmark$ &  &  &  &  \\
T015 & pick up the bar of soap from the second-lowest wall shelf and place it on the lowest shelf &  & $\checkmark$ & $\checkmark$ & $\checkmark$ &  &  &  &  \\
T016 & stand the soap bottle upright & $\checkmark$ &  &  &  &  &  &  &  \\
T017 & put the toilet paper roll into the bin & $\checkmark$ & $\checkmark$ & $\checkmark$ &  &  &  &  &  \\
T018 & close the top bedside drawer & $\checkmark$ & $\checkmark$ & $\checkmark$ & $\checkmark$ & $\checkmark$ & $\checkmark$ & $\checkmark$ &  \\
T019 & pick up the basket and lift it &  &  &  &  &  &  &  &  \\
T020 & put the mug in the basket & $\checkmark$ & $\checkmark$ & $\checkmark$ &  & $\checkmark$ & $\checkmark$ & $\checkmark$ & $\checkmark$ \\
T021 & open the top bedside drawer & $\checkmark$ & $\checkmark$ &  &  &  &  &  & $\checkmark$ \\
T022 & put the apple on the plate on the table & $\checkmark$ & $\checkmark$ & $\checkmark$ & $\checkmark$ & $\checkmark$ & $\checkmark$ & $\checkmark$ & $\checkmark$ \\
T023 & pick up the bowl beside the sink and put it into the sink &  & $\checkmark$ & $\checkmark$ & $\checkmark$ &  & $\checkmark$ &  & $\checkmark$ \\
T024 & put the cheese on the plate on the table &  & $\checkmark$ & $\checkmark$ &  & $\checkmark$ & $\checkmark$ &  &  \\
T025 & close the oven door in front of you &  &  & $\checkmark$ &  &  &  &  &  \\
T026 & put the cup into the box & $\checkmark$ & $\checkmark$ & $\checkmark$ & $\checkmark$ & $\checkmark$ & $\checkmark$ & $\checkmark$ & $\checkmark$ \\
T027 & stack the two cups on the table & $\checkmark$ &  & $\checkmark$ & $\checkmark$ &  &  &  &  \\
T028 & lift the eggplant from the table by 0.3 meters & $\checkmark$ &  &  & $\checkmark$ &  &  &  &  \\
T029 & lift the plate from the table by 0.3 meters & $\checkmark$ &  & $\checkmark$ &  &  &  &  &  \\
T030 & lift the salt shaker from the table by 0.3 meters &  &  & $\checkmark$ & $\checkmark$ &  &  &  &  \\
T031 & put the mug on the plate on the table & $\checkmark$ &  & $\checkmark$ & $\checkmark$ & $\checkmark$ & $\checkmark$ &  &  \\
T032 & open the oven door in front of you & $\checkmark$ & $\checkmark$ &  &  & $\checkmark$ & $\checkmark$ & $\checkmark$ & $\checkmark$ \\
T033 & pick up the frying pan from the table beside the stove and place it on the stove & $\checkmark$ & $\checkmark$ & $\checkmark$ &  &  &  &  &  \\
T034 & stand the canned drink that is lying on its side upright on the table & $\checkmark$ &  &  &  &  &  &  &  \\
T035 & put the statue into the box & $\checkmark$ & $\checkmark$ & $\checkmark$ & $\checkmark$ & $\checkmark$ &  & $\checkmark$ &  \\
T036 & lift the cup from the table with five objects &  &  &  &  &  &  &  &  \\
T037 & lift the dumbbell from the edge of the table &  &  &  &  & $\checkmark$ & $\checkmark$ &  &  \\
T038 & lift the statue from the edge of the table &  &  &  &  &  &  &  &  \\
T039 & lift the watering can from the edge of the table &  &  &  &  &  &  &  &  \\
T040 & pick up the basket and tilt it to pour the block out &  &  & $\checkmark$ & $\checkmark$ &  &  &  &  \\
T041 & pick up the cup and pour its ice cube out onto the surface & $\checkmark$ & $\checkmark$ &  & $\checkmark$ &  & $\checkmark$ & $\checkmark$ &  \\
T042 & push the basketball across the table & $\checkmark$ & $\checkmark$ & $\checkmark$ & $\checkmark$ & $\checkmark$ & $\checkmark$ &  &  \\
T043 & push the small block into the target region & $\checkmark$ & $\checkmark$ & $\checkmark$ &  &  &  &  &  \\
T044 & pick up the remote control and place it in the basket & $\checkmark$ &  &  &  &  &  &  &  \\
T045 & stack one book on top of the other book &  &  &  &  & $\checkmark$ &  &  &  \\
T046 & pick up the tissue box and place it in the basket &  &  &  &  &  &  &  &  \\
T047 & walk to the desk, then close the specified dresser drawer & $\checkmark$ & $\checkmark$ & $\checkmark$ &  &  & $\checkmark$ & $\checkmark$ &  \\
T048 & walk to the desk, close the laptop, then walk to the trash can & $\checkmark$ & $\checkmark$ & $\checkmark$ & $\checkmark$ &  &  &  &  \\
T049 & walk to the desk, then put the ice cube into the glass cup & $\checkmark$ &  &  &  & $\checkmark$ &  & $\checkmark$ & $\checkmark$ \\
T050 & walk to the desk, then move the glass cup to the center & $\checkmark$ & $\checkmark$ & $\checkmark$ &  &  &  & $\checkmark$ &  \\
T051 & walk to the desk, then open the laptop & $\checkmark$ &  &  & $\checkmark$ &  &  &  &  \\
T052 & walk to the desk, then pick up the glass cup &  &  &  &  & $\checkmark$ & $\checkmark$ & $\checkmark$ & $\checkmark$ \\
T053 & walk to the trash can, walk to the desk, then pull the chair out & $\checkmark$ & $\checkmark$ & $\checkmark$ & $\checkmark$ &  &  & $\checkmark$ &  \\
T054 & walk to the trash can, then throw the empty bottle from the side table into it & $\checkmark$ &  & $\checkmark$ &  & $\checkmark$ &  & $\checkmark$ &  \\
T055 & walk to the rightmost window, then pick up the cardboard box from the floor and lift it &  &  &  &  &  &  &  &  \\
T056 & close the laptop, walk to the trash can, then pick up the cardboard box and lift it &  &  &  &  & $\checkmark$ &  &  &  \\
T057 & put the ice cube in the cup, walk to the rightmost window, then pick up the cardboard box from the floor &  &  &  &  &  &  &  &  \\
T058 & open the dresser drawer, then take out the tissue box &  &  &  &  & $\checkmark$ & $\checkmark$ & $\checkmark$ &  \\
T059 & pull the chair out from under the desk, walk to the trash can, then pick up and lift the cardboard box &  &  &  &  &  &  &  &  \\
T060 & put the sugar cube into the open jar, then put the lid back on &  & $\checkmark$ & $\checkmark$ &  &  &  &  &  \\
T061 & walk to the sink, then pick up the soap bottle &  &  &  &  &  &  &  &  \\
T062 & walk to the sink, then pick up the spray bottle &  &  &  &  &  &  &  &  \\
T063 & walk to the sink, then pick up the toilet-paper roll &  &  &  &  &  &  & $\checkmark$ &  \\
T064 & walk to the toilet, then close the toilet lid & $\checkmark$ & $\checkmark$ & $\checkmark$ &  &  &  &  &  \\
T065 & walk to the toilet, then open the toilet lid & $\checkmark$ & $\checkmark$ &  & $\checkmark$ & $\checkmark$ & $\checkmark$ &  & $\checkmark$ \\
T066 & close the bathroom cabinet door, then open it & $\checkmark$ &  &  &  &  &  &  &  \\
T067 & close the shower door, then open it & $\checkmark$ &  &  &  &  &  &  &  \\
T068 & close the toilet lid, then open it & $\checkmark$ & $\checkmark$ &  &  &  &  &  &  \\
T069 & walk to the shower, then close the shower door & $\checkmark$ & $\checkmark$ & $\checkmark$ & $\checkmark$ &  & $\checkmark$ & $\checkmark$ &  \\
T070 & walk to the bathtub, then pick up the soap bottle &  &  &  &  & $\checkmark$ &  &  &  \\
T071 & walk to the shower, then open the shower door & $\checkmark$ & $\checkmark$ & $\checkmark$ &  &  &  &  &  \\
T072 & walk to the bathtub, then put the sponge in it & $\checkmark$ & $\checkmark$ & $\checkmark$ &  & $\checkmark$ & $\checkmark$ &  & $\checkmark$ \\
T073 & walk to the bathtub, then stand the soap bottle upright & $\checkmark$ & $\checkmark$ &  &  &  &  &  &  \\
T074 & open the bathroom cabinet door, then close it & $\checkmark$ &  &  &  &  &  &  &  \\
T075 & open the lower bathroom drawer, then close it &  &  &  &  &  &  &  &  \\
T076 & open the shower door, then close it & $\checkmark$ & $\checkmark$ & $\checkmark$ &  &  &  &  &  \\
T077 & open the toilet lid, then close it & $\checkmark$ &  &  &  &  &  &  &  \\
T078 & approach the desk, close the laptop, then approach the bed & $\checkmark$ & $\checkmark$ & $\checkmark$ & $\checkmark$ & $\checkmark$ & $\checkmark$ &  & $\checkmark$ \\
T079 & walk to the desk and lift the basket &  &  &  &  &  &  &  &  \\
T080 & walk to the desk and open the laptop & $\checkmark$ & $\checkmark$ & $\checkmark$ & $\checkmark$ &  &  &  &  \\
T081 & walk to the desk and put the boxed food in the basket & $\checkmark$ &  &  &  & $\checkmark$ & $\checkmark$ & $\checkmark$ &  \\
T082 & walk to the desk and put the mug in the basket & $\checkmark$ &  & $\checkmark$ &  & $\checkmark$ &  & $\checkmark$ &  \\
T083 & walk to the laundry hamper and close its lid &  &  & $\checkmark$ & $\checkmark$ & $\checkmark$ & $\checkmark$ & $\checkmark$ & $\checkmark$ \\
T084 & walk to the safe and close its door & $\checkmark$ & $\checkmark$ & $\checkmark$ &  &  &  &  &  \\
T085 & walk to the cardboard box on the floor and open its flap & $\checkmark$ & $\checkmark$ & $\checkmark$ & $\checkmark$ &  & $\checkmark$ & $\checkmark$ &  \\
T086 & walk to the laundry hamper and open its lid & $\checkmark$ & $\checkmark$ &  &  &  &  &  &  \\
T087 & open the drawer, then close it & $\checkmark$ & $\checkmark$ & $\checkmark$ &  &  &  &  &  \\
T088 & open the laptop, then close it & $\checkmark$ & $\checkmark$ &  &  &  &  &  & $\checkmark$ \\
T089 & open the top drawer, then close it & $\checkmark$ & $\checkmark$ &  &  &  &  &  &  \\
T090 & Put the can, then the boxed food, then the mug in the same larger basket. Stable stacking is allowed &  & $\checkmark$ &  &  &  &  &  &  \\
T091 & walk to the cabinet and close it & $\checkmark$ & $\checkmark$ & $\checkmark$ & $\checkmark$ & $\checkmark$ & $\checkmark$ & $\checkmark$ &  \\
T092 & walk to the cabinet and open it & $\checkmark$ & $\checkmark$ &  &  & $\checkmark$ &  &  &  \\
T093 & walk to the drawer and close it & $\checkmark$ & $\checkmark$ & $\checkmark$ & $\checkmark$ & $\checkmark$ & $\checkmark$ & $\checkmark$ & $\checkmark$ \\
T094 & walk to the drawer, open it, then close the same drawer & $\checkmark$ &  &  &  &  & $\checkmark$ &  &  \\
T095 & walk to the drawer and open it & $\checkmark$ & $\checkmark$ &  & $\checkmark$ &  &  &  &  \\
T096 & walk to the oven from far away and open the oven door & $\checkmark$ & $\checkmark$ &  &  &  &  &  & $\checkmark$ \\
T097 & walk to the sink and put the cup into the sink & $\checkmark$ &  & $\checkmark$ &  & $\checkmark$ & $\checkmark$ & $\checkmark$ & $\checkmark$ \\
T098 & walk to the stove and put the pan on the stove & $\checkmark$ &  &  &  &  &  &  &  \\
T099 & walk to the table, then lift the bowl &  &  &  &  &  & $\checkmark$ &  & $\checkmark$ \\
T100 & walk to the table, then lift the salt shaker &  &  &  &  & $\checkmark$ &  & $\checkmark$ & $\checkmark$ \\
T101 & walk to the table, then put the apple on the plate & $\checkmark$ & $\checkmark$ & $\checkmark$ &  & $\checkmark$ &  &  & $\checkmark$ \\
T102 & walk to the table, then put the bread on the plate & $\checkmark$ &  &  &  & $\checkmark$ &  &  &  \\
T103 & walk to the table, then put the cheese on the plate & $\checkmark$ & $\checkmark$ & $\checkmark$ &  & $\checkmark$ &  &  &  \\
T104 & walk to the table, then put the mug on the plate & $\checkmark$ & $\checkmark$ & $\checkmark$ &  & $\checkmark$ &  &  &  \\
T105 & walk to the table and stand the canned drink upright & $\checkmark$ &  & $\checkmark$ &  &  &  &  &  \\
T106 & pick up the handled basket with the banana in it, carry it to the closest desk, and put the basket down while keeping the banana inside & $\checkmark$ & $\checkmark$ &  &  &  &  &  &  \\
T107 & pick up the coffee drink and throw it into the trash can & $\checkmark$ & $\checkmark$ & $\checkmark$ & $\checkmark$ &  &  &  &  \\
T108 & walk to the fridge, then walk to the dishwasher & $\checkmark$ &  &  &  &  &  &  &  \\
T109 & walk to the fridge, then walk to the oven & $\checkmark$ & $\checkmark$ & $\checkmark$ & $\checkmark$ & $\checkmark$ &  &  &  \\
T110 & crouch down, open the microwave on the low table, and close its door & $\checkmark$ & $\checkmark$ &  &  & $\checkmark$ & $\checkmark$ &  & $\checkmark$ \\
T111 & open the drawer, take out the apple, and place it on the table & $\checkmark$ &  &  &  &  &  &  &  \\
T112 & walk to the oven, then walk to the fridge & $\checkmark$ & $\checkmark$ & $\checkmark$ &  &  &  &  &  \\
T113 & put the apple and banana into the box & $\checkmark$ & $\checkmark$ & $\checkmark$ &  &  &  &  &  \\
T114 & pick up the apple from the table, turn around in place, and drop the apple into the trash can behind you & $\checkmark$ &  & $\checkmark$ & $\checkmark$ & $\checkmark$ &  &  &  \\
T115 & walk to the table, then lift the watering can by 30 cm & $\checkmark$ &  &  &  & $\checkmark$ &  &  &  \\
T116 & walk to the table, then put the candle into the basket on the table & $\checkmark$ & $\checkmark$ & $\checkmark$ &  &  &  &  &  \\
T117 & walk to the table, then put the tissue box into the basket on the table & $\checkmark$ &  &  &  & $\checkmark$ &  &  &  \\
T118 & pick up the basket and place it on the sofa & $\checkmark$ &  &  &  &  &  &  &  \\
T119 & pick up the coffee drink, approach the bin, and throw it into the bin & $\checkmark$ & $\checkmark$ & $\checkmark$ &  &  &  &  &  \\
T120 & pick up the remote and put it into the bin beside you & $\checkmark$ &  &  &  &  &  &  &  \\
T121 & pick up the statue and place it on the sofa & $\checkmark$ & $\checkmark$ & $\checkmark$ & $\checkmark$ &  &  &  &  \\
T122 & walk to the lower-left drawer of the dresser, then crouch down and close it & $\checkmark$ & $\checkmark$ & $\checkmark$ & $\checkmark$ & $\checkmark$ & $\checkmark$ & $\checkmark$ & $\checkmark$ \\
T123 & walk to the drawer and open it &  &  &  &  & $\checkmark$ & $\checkmark$ &  & $\checkmark$ \\
\multicolumn{10}{@{}l}{\emph{Unseen scenes}} \\
S001 & pick up the folder from the nearest desk and insert it into the middle shelf of the file rack & $\checkmark$ &  &  &  &  &  &  &  \\
S002 & grasp the folder from the middle shelf and move it completely outside the shelf space & $\checkmark$ & $\checkmark$ & $\checkmark$ & $\checkmark$ &  &  &  &  \\
S003 & close the laundry hamper lid & $\checkmark$ & $\checkmark$ & $\checkmark$ & $\checkmark$ & $\checkmark$ & $\checkmark$ & $\checkmark$ & $\checkmark$ \\
S004 & close the safe door & $\checkmark$ & $\checkmark$ & $\checkmark$ &  &  &  &  &  \\
S005 & open the laundry hamper lid & $\checkmark$ &  &  &  &  &  &  &  \\
S006 & open the safe door & $\checkmark$ & $\checkmark$ & $\checkmark$ &  &  &  &  &  \\
S007 & remove the folder from the shelf, then place it on the desk &  &  &  &  &  &  &  &  \\
S008 & walk to the bathing area, then pick up the scrub brush &  &  &  &  &  & $\checkmark$ &  &  \\
S009 & walk to the dresser and close its drawer & $\checkmark$ & $\checkmark$ & $\checkmark$ &  & $\checkmark$ & $\checkmark$ &  & $\checkmark$ \\
S010 & walk to the dresser and open its drawer & $\checkmark$ & $\checkmark$ &  &  &  &  &  &  \\
S011 & open the safe door, then close it & $\checkmark$ & $\checkmark$ &  & $\checkmark$ &  &  &  & $\checkmark$ \\
\end{longtable}

\end{document}